\pdfoutput=1
\documentclass{article}

\usepackage{iclr2027_conference,times}
\usepackage[T1]{fontenc}

\usepackage{amsmath}
\usepackage{amssymb}
\usepackage{amsthm}
\usepackage{multirow}
\usepackage{array}
\usepackage{booktabs}
\usepackage[table]{xcolor}
\usepackage{tabularx}
\usepackage{listings}
\usepackage{graphicx}
\usepackage{placeins}
\usepackage{wrapfig}
\usepackage{url}
\usepackage[
  colorlinks=true,
  linkcolor=blue!55!black,
  citecolor=blue!55!black,
  urlcolor=blue!55!black,
  pdftitle={CoverKG: Coverage and Compactness Dual Rewards for Knowledge Graph Extraction},
  pdfauthor={Wenzhuo Fan, Xintong Li, Yaoze Zhang, Qinyuan Qin, Gaopeng Wang, Yao Zhu, Botian Shi, Chunlong Huang, Pinlong Cai}
]{hyperref}

\lstdefinelanguage{YAML}{
  sensitive=false,
  morekeywords={true,false,null},
  morecomment=[l]{\#},
  morestring=[b]",
  morestring=[b]'
}
\lstdefinestyle{yamlconfig}{
  language=YAML,
  basicstyle=\ttfamily\scriptsize,
  keywordstyle=\color{blue!60!black},
  commentstyle=\color{black!55},
  stringstyle=\color{green!40!black},
  columns=fullflexible,
  keepspaces=true,
  showstringspaces=false,
  breaklines=true,
  breakatwhitespace=true,
  frame=single,
  rulecolor=\color{black!20},
  backgroundcolor=\color{black!2},
  xleftmargin=6pt,
  xrightmargin=6pt,
  framexleftmargin=4pt,
  framexrightmargin=4pt,
  aboveskip=4pt,
  belowskip=2pt
}

\newcolumntype{L}{>{\raggedright\arraybackslash}X}
\newcolumntype{Y}{>{\centering\arraybackslash}X}
\newcolumntype{R}[1]{>{\hsize=#1\hsize\centering\arraybackslash}X}
\newtheorem{proposition}{Proposition}

\providecommand{\Description}[1]{}
\renewcommand{\arraystretch}{1.1}

\title{CoverKG: Coverage and Compactness Dual Rewards for Knowledge Graph Extraction}

\author{%
Wenzhuo Fan$^{1,2,*}$ \quad
Xintong Li$^{2,*}$ \quad
Yaoze Zhang$^{1}$ \quad
Qinyuan Qin$^{1}$ \quad
Gaopeng Wang$^{3}$ \\
\textbf{Yao Zhu$^{4}$ \quad
Botian Shi$^{1}$ \quad
Chunlong Huang$^{2,\dagger}$ \quad
Pinlong Cai$^{1,\dagger}$} \\[4pt]
$^1$Shanghai Artificial Intelligence Laboratory, Shanghai, China \\
$^2$Harbin Engineering University, Yantai, China \\
$^3$Xiamen University, Xiamen, China \\
$^4$Renmin University of China, Suzhou, China \\[3pt]
\small $^*$Equal contribution. \quad $^\dagger$Corresponding author.
}

\iclrpreprintcopy

\begin{document}

\maketitle

\begin{abstract}
Knowledge-graph-based retrieval-augmented generation relies on an LLM extractor to build a graph index, the quality of which directly governs retrieval effectiveness and storage efficiency. 
Yet existing methods supervise the extractor only through downstream QA accuracy. 
This sparse, end-to-end signal cannot diagnose whether failures arise from insufficient semantic coverage or from redundant extractions that introduce noise into retrieval.
We introduce CoverKG, a framework that characterizes index quality through two complementary objectives, namely coverage and compactness, and converts this characterization into a construction-time training signal that can be computed for every source chunk and used to optimize the extractor with reinforcement learning.
Coverage aligns the source sentences with the extracted graph elements to pinpoint missing semantics at the sentence level. Compactness evaluates each element's marginal contribution relative to the other elements in the same extraction, directly penalizing redundancy. 
A composite reward balancing both objectives drives policy optimization. The framework is readily applicable to the graph construction stage of various graph-based RAG systems.
Experiments across multiple graph-based RAG pipelines and QA benchmarks show that, even under the same downstream evaluation protocol as prior work, extractors trained with CoverKG consistently achieve higher accuracy with more compact graph indices, demonstrating that per-chunk, dual-objective supervision at index construction time yields both more effective retrieval and more efficient storage.
\end{abstract}

\section{Introduction}
\label{sec:introduction}

Retrieval-augmented generation (RAG) has emerged as a standard paradigm for grounding large language models (LLMs) in external corpora, enhancing factual accuracy and incorporating domain knowledge without updating model parameters~\citep{lewis2020rag}.
A prominent line of research moves beyond flat chunk retrieval by organizing a corpus into structured entity--relation graphs, enabling multi-hop evidence discovery, entity-centric retrieval, and global sensemaking in knowledge-graph-based RAG pipelines~\citep{edge2024graphrag,guo2024lightrag,gutierrez2025hipporag2}.
In this setting, the constructed graph serves as a queryable index whose quality directly governs retrieval effectiveness and storage efficiency: it determines which source evidence remains addressable, how much irrelevant structure downstream operators must process, and ultimately the reliability and cost of retrieval.

\begin{wrapfigure}{r}{0.60\textwidth}
  \centering
  \includegraphics[width=\linewidth]{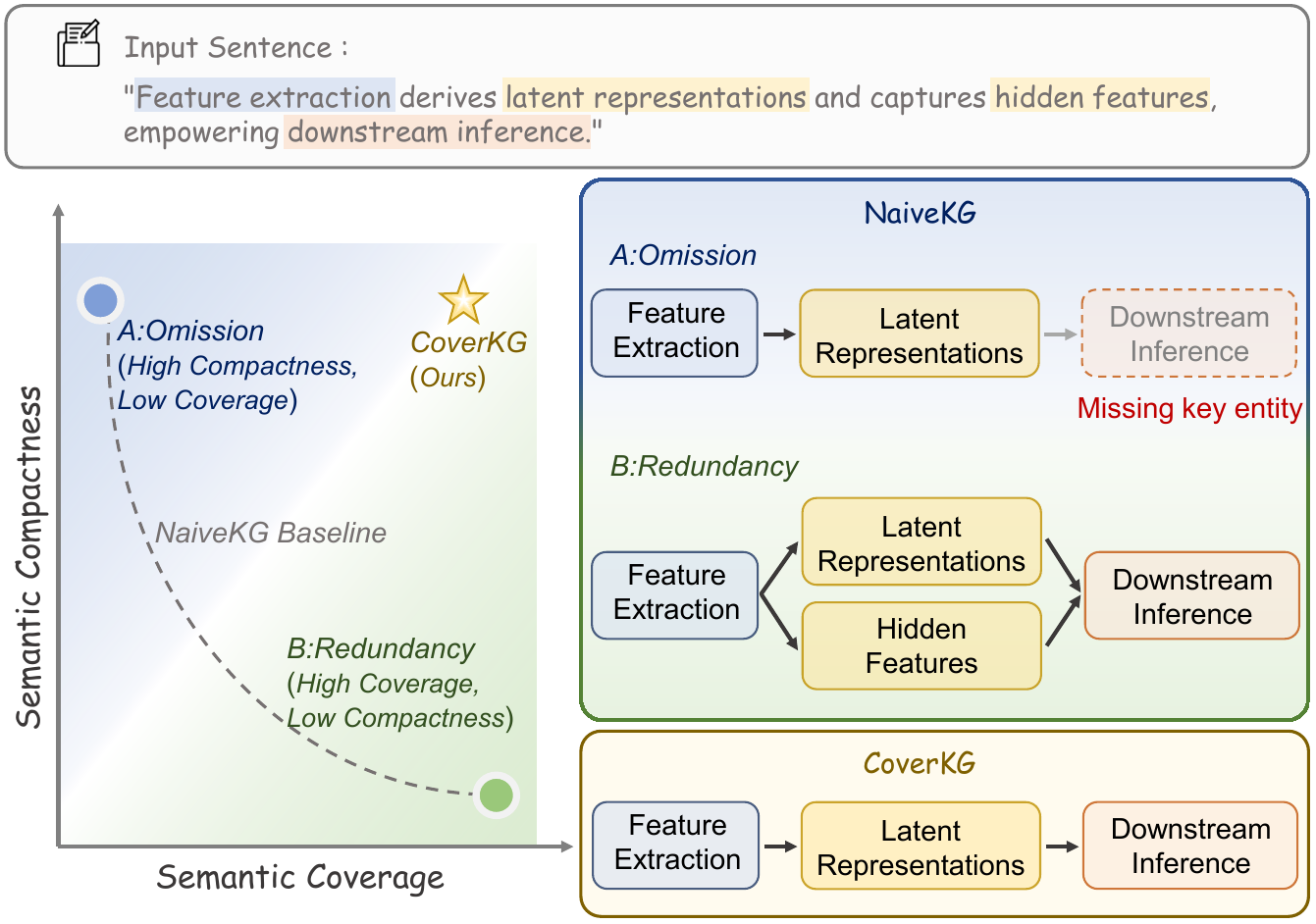}
  \caption{Comparison of knowledge graph extraction paradigms.
  NaiveKG methods suffer from either omission (A) or redundancy (B),
  whereas CoverKG jointly attains high semantic coverage and compactness.}
  \Description{Side-by-side graphs built from the same document:
  the NaiveKG graph contains several nodes whose semantics overlap,
  highlighted in a dashed box, while the CoverKG graph represents
  the same content with fewer, non-redundant nodes.}
  \label{fig:redundancy-contrast}
\end{wrapfigure}

Yet graph construction remains an unrecoverable bottleneck: semantics omitted during extraction cannot be recovered downstream.
Existing chunk-wise LLM extraction suffers from insufficient semantic coverage and redundant elements (Figure~\ref{fig:redundancy-contrast}), which respectively make evidence unretrievable and introduce retrieval noise.
Recent RL methods instead use downstream QA accuracy to supervise agents or graph builders~\citep{tsang2025autographr1,luo2025graphr1,yu2025graphragr1,li2025agentickgr}.
Because this sparse reward cannot localize either deficiency, the extractor requires a construction-time supervision signal available for every source chunk.

Under the retrieval semantics of RAG, one reliable graph element suffices to index a source semantic unit.
A high-quality index should therefore maximize semantic coverage while minimizing redundant elements.
We ask whether these objectives---coverage and compactness---can provide a construction-time reward for every source chunk to train the extractor via reinforcement learning.

\emph{CoverKG} answers this question by evaluating each candidate extraction directly against its source chunk.
Coverage matches every source sentence to its strongest thresholded graph element, following the single-hit sufficiency principle that one aligned element suffices to make a sentence retrievable, while compactness penalizes elements with little marginal contribution to coverage.
Their $F_\beta$-style combination yields a bounded reward that discourages both missing semantics and redundant extractions, and drives extractor optimization through GRPO~\citep{shao2024deepseekmath}.
Unlike end-task rewards, its components provide local diagnostics for uncovered sentences and low-utility elements, and the resulting sequence-level reward can be integrated into various graph-based RAG systems.

In summary, this paper makes the following contributions:
\begin{itemize}
  \item We formulate LLM-based knowledge graph extraction for RAG as a \emph{coverage--compactness} problem and introduce a per-chunk, construction-time supervision signal that replaces sparse downstream QA accuracy; its diagnostic components explicitly localize uncovered source sentences and low-utility graph elements.
  \item We propose a composite reward that reconciles coverage maximization with compactness enforcement within a single tunable $F_\beta$ formulation, integrating thresholded coverage matching, leave-one-out marginal utility, and participation ratio regularization into one unit-bounded signal. This formulation yields a sequence-level training signal for every source chunk that is compatible with GRPO-based policy optimization.
  \item We deploy the trained extractor as a drop-in component for mainstream graph-based RAG frameworks, achieving gains on 12 of 15 benchmark configurations (up to $+8.97$ F1) while reducing index nodes by 48\% and edges by 70\% on average across the three RAG backends, confirming that dual-objective supervision simultaneously improves retrieval effectiveness and storage efficiency.
\end{itemize}

\begin{figure*}[t]
  \centering
  \includegraphics[width=\textwidth]{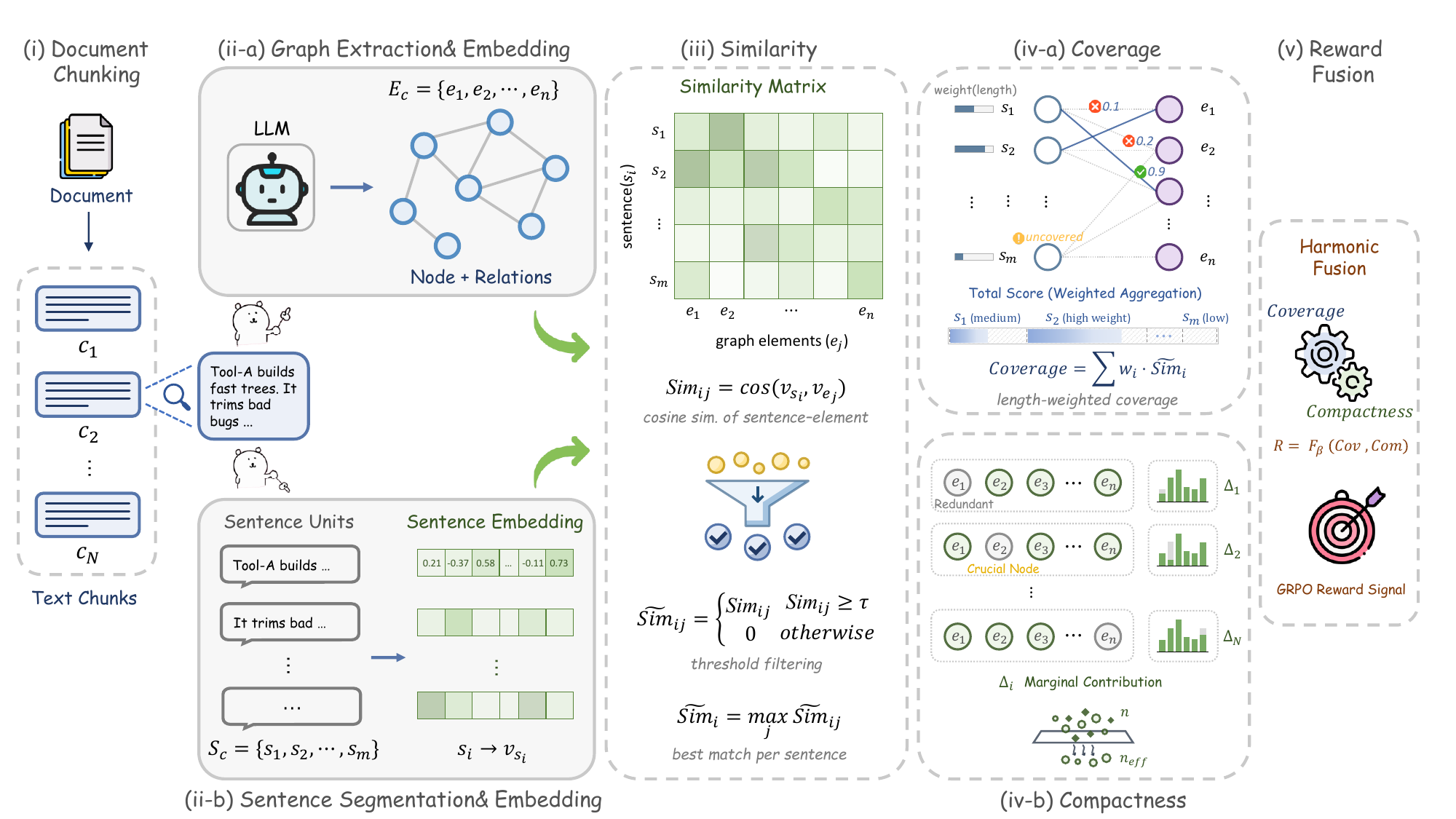}
  \caption{The CoverKG reward pipeline. A document is (i) chunked and encoded along two paths---(ii-a) LLM-based graph extraction and (ii-b) sentence embedding. From the (iii) thresholded similarity matrix, we compute (iv-a) Coverage (length-weighted sentence coverage) and (iv-b) Compactness (redundancy penalty via marginal contribution), then (v) fuse them harmonically ($F_\beta$) into the GRPO reward $R$.}
  \Description{Five-stage flow diagram: a document is chunked; an LLM extracts graph nodes and relations from each chunk while sentences are segmented and embedded in parallel; a sentence-to-element similarity matrix is thresholded; coverage and compactness scores are computed from the matrix; the two scores are fused harmonically into the GRPO reward signal.}
  \label{fig:pipeline}
\end{figure*}
\section{Related Work}
\label{sec:related}

LLM-based graph construction commonly controls extraction quality through engineering heuristics.
Prompting uses structured formats and demonstrations~\citep{zhu2024llmkgc}, while incremental extraction integrates entities and relations across documents~\citep{lairgi2024itext2kg}.
Iterative extraction recovers omitted entities through multiple passes~\citep{edge2024graphrag}.
Post-hoc canonicalization merges redundant nodes via string matching or embedding-based clustering~\citep{vashishth2018cesi}.
These strategies improve graph quality but do not directly train extraction policies against an index-quality objective.

We therefore organize related efforts that do attempt principled supervision by where the quality signal originates: against an external reference standard (\S\ref{sec:related-kg-quality}), at retrieval or reasoning time (\S\ref{sec:related-retrieval}), or through downstream QA accuracy fed back to the constructor (\S\ref{sec:related-rl-graphrag}).

\subsection{Supervising Against a Reference Standard}
\label{sec:related-kg-quality}

Reference-based quality frameworks measure completeness against required schema and population information~\citep{zaveri2016quality}.
Canonicalization methods such as CESI cluster coreferent entity and relation phrases and evaluate against gold canonical entities~\citep{vashishth2018cesi}.
Such references are generally unavailable at chunk level, where extraction quality instead depends on whether graph elements make source semantics retrievable.

\subsection{Optimizing Retrieval and Reasoning}
\label{sec:related-retrieval}

Self-RAG improves retrieval and generation through learned reflection on when to retrieve and whether evidence supports an answer~\citep{asai2024selfrag}.
Graph-R1 and GraphRAG-R1 optimize query-time retrieval and reasoning through reinforcement learning while treating the constructed graph as given~\citep{luo2025graphr1,yu2025graphragr1}.
These methods improve the use of indexed evidence but do not directly supervise the extractor.

\subsection{Supervising Graph Construction Through Downstream QA}
\label{sec:related-rl-graphrag}

AutoGraph-R1 optimizes graph construction using downstream RAG utility~\citep{tsang2025autographr1}.
Agentic-KGR couples LLM and graph updates through multi-round RL, dynamic schema expansion, and retrieval-augmented memory~\citep{li2025agentickgr}.
DeepRefine instead learns query-conditioned refinement of an existing knowledge base using a Gain-Beyond-Draft reward~\citep{huang2026deeprefineagentcompiledknowledgerefinement}.
These approaches obtain supervision from downstream task outcomes rather than direct evaluation of individual chunk extractions.
Such signals do not directly distinguish insufficient semantic coverage from redundant graph elements.
Their training objectives are also coupled to the downstream evaluation pipeline.

\noindent\textbf{Our position.}
The fundamental gap across all three lines of work is the absence of a construction-time training signal that directly characterizes index quality at the granularity of individual source chunks.
CoverKG fills this gap by optimizing the extraction policy against two complementary objectives---coverage and compactness---before the graph is ever queried.

\section{Preliminaries}
\label{sec:preliminaries}

We study the graph construction stage of a knowledge-graph-based RAG pipeline in isolation, so that index quality can be characterized and optimized at the source, before any downstream module consumes the graph.

\noindent\textbf{Graph construction as extraction.}
A corpus is partitioned into document chunks, and each chunk $c$ is the unit at which the graph is built. We segment $c$ into \emph{semantic units} $U_c = \{s_1,\ldots,s_m\}$, realized as sentences---the atomic pieces of source meaning that must remain recoverable through the index. An LLM-based extractor parameterized by $\theta$ reads $c$ and emits a set of \emph{graph elements} $E_c = \{e_1,\ldots,e_n\}$, where each $e_j$ is a textual description of an entity or a relation. The union $\bigcup_c E_c$ forms the knowledge graph index over the corpus.

\noindent\textbf{Semantic matching.}
A shared text encoder maps any unit or element to an $\ell_2$-normalized embedding, written $\mathbf{v}_{s_i}$ and $\mathbf{v}_{e_j}$. Since retrieval locates source units via the graph elements that index them, we regard an alignment as a \emph{retrievable link} only when its cosine similarity $\langle\mathbf{v}_{s_i},\mathbf{v}_{e_j}\rangle$ exceeds a threshold $\tau$, mirroring the nearest-neighbor cutoffs used at query time.

\noindent\textbf{Problem statement.}
No gold graph exists at chunk granularity, so we seek a reference-free scalar reward $R(c,E_c)\in[0,1]$ computed only from $c$, $E_c$, and their embeddings. We cast construction as reinforcement learning: the extractor is modeled as a policy $\pi_\theta$ and optimized against $R$. The reward should be high when $E_c$ faithfully covers the semantics of $c$ with a compact, nonredundant set of elements.

\section{Methodology}
\label{sec:method}

\subsection{Overview}
\label{sec:method-overview}

CoverKG characterizes index quality using two complementary objectives that trade off against each other---coverage and compactness---and converts this characterization into a construction-time training signal for every source chunk to optimize the extractor via reinforcement learning (Figure~\ref{fig:pipeline}). We require its components to provide local diagnostics, identifying \emph{which source sentence lacks coverage} and \emph{which element has low marginal utility}. A coverage term $\Gamma$ rewards indexing every source sentence with at least one element. A compactness term $C$ penalizes elements whose marginal contribution relative to the other elements in the same extraction is negligible. A composite objective combines them into a single reward that drives policy optimization.

\subsection{Coverage--Compactness Reward}
\label{sec:reward}

\noindent\textbf{Semantic coverage matrix.}
Using the $\ell_2$-normalized embeddings, the alignment between source sentence $s_i$ and element $e_j$ is the cosine similarity $\mathrm{Sim}_{ij}=\langle\mathbf{v}_{s_i},\mathbf{v}_{e_j}\rangle\in[-1,1]$. A weak match should not count as a retrieval-capable link, so CoverKG keeps only alignments above the threshold $\tau$:
\begin{equation}
  \widetilde{\mathrm{Sim}}_{ij} =
  \begin{cases}
    \mathrm{Sim}_{ij}, & \mathrm{Sim}_{ij} \geq \tau, \\
    0, & \mathrm{otherwise}.
  \end{cases}
  \label{eq:threshold}
\end{equation}
Thresholding mirrors the nearest-neighbor cutoffs applied at query time; since $\tau\ge 0$, the truncation guarantees $\widetilde{\mathrm{Sim}}_{ij}\in[0,1]$, the non-negativity that the coverage function relies on. It is one of only two reward hyperparameters; its selection---determined via Otsu's method~\citep{otsu1979threshold} on a high-quality reference dataset---and the encoder choice are described in \S\ref{sec:implementation-details}.

\noindent\textbf{Coverage.}
Coverage aligns source sentences with extracted graph elements to pinpoint missing semantics at the sentence level. A source sentence is recoverable as soon as \emph{one} element indexes it, so CoverKG scores its coverage $\phi$ by the strongest surviving alignment,
\begin{equation}
  \phi(s_i;E_c) = \max_{1 \leq j \leq n} \widetilde{\mathrm{Sim}}_{ij}.
  \label{eq:cover}
\end{equation}
This \emph{single-hit sufficiency} matches the recall-first semantics of RAG and makes coverage insensitive to duplicate elements, delegating redundancy control to the compactness term. Chunk-level coverage $\Gamma$ is the length-weighted average of per-sentence coverage:
\begin{align}
  w_i &= \frac{\sqrt{\mathrm{len}(s_i)}}{\sum_{k=1}^{m}\sqrt{\mathrm{len}(s_k)}}, \label{eq:weight} \\
  \Gamma(E_c) &= \sum_{i=1}^{m} w_i \, \phi(s_i;E_c), \label{eq:coverage}
\end{align}
where the concave square-root weighting gives more informative sentences greater influence while damping the tendency of a few long sentences to dominate. Since $\widetilde{\mathrm{Sim}}_{ij}\in[0,1]$ and the weights form a convex combination, $\Gamma(E_c)\in[0,1]$. Moreover, $\Gamma$ is monotone and submodular in $E_c$, which corresponds to a weighted facility-location form whose marginal gains admit memoized evaluation~\citep{lin2011submodular,iyer2019memoization}, so removing an element never increases coverage.

\noindent\textbf{Marginal contribution compactness.}
Compactness penalizes redundancy through each element's leave-one-out marginal $\Delta_j = \Gamma(E_c) - \Gamma(E_c \setminus \{e_j\})\ge 0$~\citep{conforti1984submodular}. Non-negativity follows from the monotonicity of $\Gamma$: an element is useful to the extent that its removal lowers sentence coverage, whereas redundant elements have $\Delta_j\approx 0$. All marginals can be computed exactly in $O(mn)$ time using each sentence's top-two thresholded alignments (Appendix~\ref{app:marginals}).

We aggregate the marginals into an \emph{effective number of useful elements} via a participation ratio, and define compactness $C$ as its fraction of the extraction:
\begin{align}
  n_{\mathrm{eff}} &=
  \frac{\bigl(\sum_{j}\Delta_j\bigr)^2}{\sum_{j}\Delta_j^2}, \label{eq:neff} \\
  C(E_c) &= \frac{n_{\mathrm{eff}}}{n}\in[0,1]. \label{eq:compactness}
\end{align}
We use the convention $n_{\mathrm{eff}}=0$ when all marginals vanish, and set $C(E_c)=R(c,E_c)=0$ when $n=0$. The participation ratio reaches its maximum $n_{\mathrm{eff}}=n$ when all marginals are uniform and approaches~$1$ as contributions concentrate on a single element, thus providing a differentiable measure of how many elements contribute meaningfully without relying on a brittle hard count. Duplicating an element adds a near-zero $\Delta$, leaving $n_{\mathrm{eff}}$ almost unchanged while increasing $n$, so compactness falls. The two objectives use complementary normalizations: $\Gamma$ averages over the $m$ source sentences, while $C$ divides by the $n$ extracted elements. Consequently, when adding a new element keeps both Coverage and the marginal contributions of all existing elements unchanged, neither Compactness nor the total reward will increase.

\noindent\textbf{Reward.}
The composite reward balancing both objectives drives policy optimization. CoverKG combines the two terms in a weighted harmonic mean analogous to the $F_\beta$ score:
\begin{equation}
  R\left(c,E_c\right) =
  \left(1+\beta^2\right)\,
  \frac{\Gamma(E_c)\, C(E_c)}
       {\beta^2\, C(E_c) + \Gamma(E_c) + \epsilon}.
  \label{eq:reward}
\end{equation}
Here, $\epsilon>0$ is a small numerical stabilizer that prevents a $0/0$ indeterminate when both terms vanish. The parameter $\beta$ controls the relative emphasis: $\beta>1$ upweights coverage, whereas $\beta<1$ favors compactness; sensitivity to $\beta$ is examined in \S\ref{sec:ablation}. The harmonic form encourages \emph{both} terms high, so padding the output raises no term and lowers $C$. The reward components also provide local diagnostics: a low $\phi(s_i;E_c)$ localizes a sentence with insufficient coverage and a low $\Delta_j$ identifies a redundant element. Encoding costs $O((m+n)d)$ and the alignment matrix $O(mnd)$ for embedding dimension $d$, after which coverage, all marginals (Appendix~\ref{app:marginals}), and the reward are computed in $O(mn)$---the same order as a single matrix multiplication, adding negligible overhead to the extraction.

\subsection{Policy Optimization with GRPO}
\label{sec:grpo-training}

Following supervised initialization~\citep{ouyang2022training}, we optimize the SFT checkpoint with Group Relative Policy Optimization (GRPO)~\citep{shao2024deepseekmath}. For each chunk $c$, we sample $G$ candidate extractions from $\pi_{\theta_{\mathrm{old}}}$, score them with Eq.~\eqref{eq:reward}, and standardize rewards within the group to obtain advantages. All tokens of a candidate share its sequence-level advantage. We optimize the clipped GRPO objective with KL regularization toward the SFT reference policy. The full objective and training settings are provided in Appendices~\ref{app:grpo-objective} and~\ref{app:training-config}, respectively.

\section{Experiments}
\label{sec:experiments}

Our evaluation tests the central claim of CoverKG: that per-chunk, dual-objective supervision at index construction time yields both more effective retrieval and more efficient storage, and that this improvement transfers across diverse graph-based RAG pipelines independently of the backend. We organize the study around three research questions.
\begin{itemize}
  \item \textbf{RQ1 (Effectiveness).} Does an extractor trained with CoverKG improve downstream QA accuracy across heterogeneous backends and across both single-hop and multi-hop tasks?
  \item \textbf{RQ2 (Reward design).} How do the coverage and compactness objectives and the balance parameter $\beta$ each contribute to index quality and downstream utility?
  \item \textbf{RQ3 (Efficiency).} Does the more compact graph index translate into more efficient storage at deployment time without sacrificing downstream quality?
\end{itemize}

\subsection{Experimental Setup}
\label{sec:experimental-setup}
\label{sec:implementation-details}

\noindent\textbf{Baselines.}
We compare along two axes. The \emph{training objective} axis holds the extractor architecture fixed and isolates the effect of the CoverKG reward: \textbf{Base} denotes the untrained instruction-tuned extractor, \textbf{SFT} adds supervised fine-tuning on the extraction corpus, and \textbf{CoverKG} further optimizes the SFT checkpoint with our composite reward under GRPO. To decouple the reward from any single retrieval architecture, every trained extractor is plugged into three structurally distinct \emph{backends}---\textbf{GraphRAG}~\citep{edge2024graphrag}, \textbf{LightRAG}~\citep{guo2024lightrag}, and \textbf{HippoRAG2}~\citep{gutierrez2025hipporag2}---which differ in graph schema, retrieval mechanism, and query-time traversal strategy.

\noindent\textbf{Datasets and Evaluation Metrics.}
\textit{Training data.} CoverKG requires no gold graphs. The extractor is first trained via supervised fine-tuning on a Wikipedia-derived extraction set (3K samples) to initialize the extractor with a valid output format, then optimized with GRPO on source corpora from HotpotQA (15K samples) and MuSiQue (1K samples)~\citep{yang2018hotpotqa,trivedi2022musique}; the reward is computed only from each chunk and its extraction (\S\ref{sec:reward}), so the QA annotations are never used as supervision.
\textit{Evaluation benchmarks.} We report on five benchmarks in two regimes: \emph{single-hop / factual} QA on Natural Questions and PopQA~\citep{kwiatkowski2019natural,mallen2023popqa}, and \emph{multi-hop reasoning} QA on HotpotQA, 2WikiMultiHopQA (2Wiki), and MuSiQue~\citep{yang2018hotpotqa,ho2020constructing,trivedi2022musique}.
For domain-level analysis, we additionally adopt the Medical domain of GraphRAG-Bench~\citep{xiang2026graphragbench}, which spans fact retrieval, complex reasoning, contextual summarization, and creative generation, evaluating both graph construction and final generation quality.
\textit{Metrics.} We report token-level F1~\citep{rajpurkar2016squad} for answer quality on the five QA benchmarks. On GraphRAG-Bench, we follow the benchmark protocol and report answer correctness (ACC), ROUGE-L, coverage (Cov.), and faithfulness (Faith.) per question type. At the graph level, we report node and edge counts, average degree, and clustering coefficient to quantify structural efficiency.

\noindent\textbf{Implementation Details.}
We use Qwen3-8B~\citep{yang2025qwen3} as the extractor and Qwen3-Embedding-4B~\citep{zhang2025qwen3embedding} as the encoder. The retrieval threshold is $\tau{=}0.63$, selected by Otsu's method on a high-quality reference dataset. We default to $\beta{=}1$ and sweep $\{0.5,1,2\}$ in \S\ref{sec:ablation}. Training hyperparameters and the compute environment are reported in Appendix~\ref{app:training-config}.

\begin{table*}[t]
  \caption{QA results (token-level F1). Best result per backend and benchmark is bolded.}
  \label{tab:main-results}
  \centering
  \small
  \begin{tabularx}{\textwidth}{YYYYYYY}
    \toprule
    \multirow{2}{*}{\textbf{Method}} &
    \multirow{2}{*}{\textbf{Extractor}} &
    \multicolumn{2}{c}{\textbf{Single-hop}} &
    \multicolumn{3}{c}{\textbf{Multi-hop}} \\
    \cmidrule(r){3-4} \cmidrule(l){5-7}
    & & \textbf{NQ} & \textbf{PopQA} & \textbf{HotpotQA} & \textbf{2Wiki} & \textbf{MuSiQue} \\
    \midrule
             & Base    & 12.93 & 17.38 & 13.58 & 12.10 & 8.18 \\
    GraphRAG & SFT     & 13.65 & 18.19 & 12.35 & 10.86 & 7.58 \\
             & CoverKG & \textbf{13.73} & \textbf{20.05} & \textbf{14.72} & \textbf{12.28} & \textbf{8.80} \\
    \hline
             & Base    & 12.99 & 9.72 & \textbf{12.81} & 11.27 & \textbf{7.23} \\
    LightRAG & SFT     & 12.90 & 12.08 & 6.11 & 7.63 & 3.36 \\
             & CoverKG & \textbf{13.77} & \textbf{18.69} & 11.88 & \textbf{11.53} & 6.85 \\
    \hline
             & Base    & \textbf{43.14} & 69.66 & 69.06 & 55.32 & 35.80 \\
    HippoRAG2 & SFT     & 42.71 & 70.24 & 71.44 & 57.64 & 37.14 \\
             & CoverKG & 42.66 & \textbf{70.61} & \textbf{72.01} & \textbf{58.56} & \textbf{37.17} \\
    \hline
  \end{tabularx}
\end{table*}

\subsection{Main Results}
\label{sec:main-results}

\noindent\textbf{Per-backend analysis.}
Under \emph{GraphRAG}, CoverKG achieves the best F1 on all five benchmarks; the largest gain is on PopQA (+2.67 over Base, +1.86 over SFT). Under \emph{LightRAG}, CoverKG achieves the best performance on three of five benchmarks, with HotpotQA and MuSiQue being the exceptions; nonetheless, it still substantially mitigates SFT's severe degradation on HotpotQA---raising F1 from 6.11 to 11.88. Within the \emph{HippoRAG2} framework, CoverKG yields improvements on four out of five benchmarks, with only a marginal difference of 0.48 points on NQ.

\begin{figure}[!b]
  \centering
  \includegraphics[width=\textwidth]{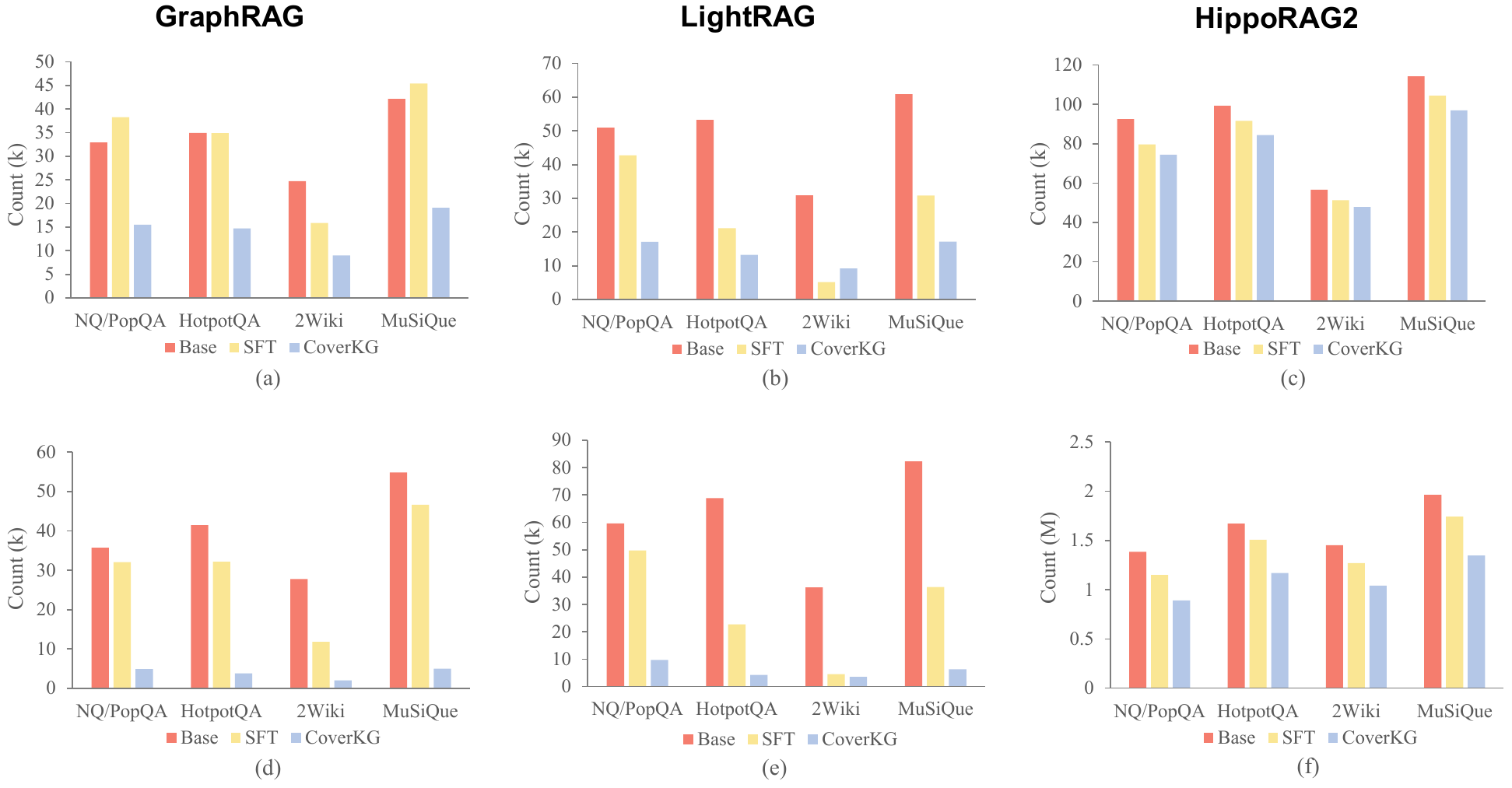}
  \caption{Node and edge counts across backends and corpora for Base, SFT, and CoverKG.}
  \Description{Grid of six grouped bar charts, node counts on the top row and edge counts on the bottom row, for the GraphRAG, LightRAG, and HippoRAG2 backends across four indexed QA corpora supporting five evaluation benchmarks, each comparing Base, SFT, and CoverKG; the CoverKG bars are consistently the shortest.}
  \label{fig:domain-graphsize}
\end{figure}

Table~\ref{tab:main-results} and Figure~\ref{fig:domain-graphsize} address RQ1 from two complementary angles: downstream QA quality and graph-index size. CoverKG improves over Base on 12 of 15 backend--benchmark cells, with positive gains ranging from +0.18~F1 (GraphRAG/2Wiki) to +8.97~F1 (LightRAG/PopQA). These gains appear across three structurally distinct backends, indicating that they stem from index quality rather than from a particular retrieval mechanism. A breakdown by task regime is provided in Appendix~\ref{app:task-profile}.

\noindent\textbf{SFT failure mode.}
SFT degrades LightRAG by up to 6.70~F1 on HotpotQA and 3.64~F1 on 2Wiki, indicating that format-only supervision can produce graphs misaligned with a backend's retrieval heuristic. CoverKG's quality signal provides calibration beyond format compliance: it substantially recovers the SFT degradation on HotpotQA and surpasses Base on 2Wiki.

\noindent\textbf{Graph size.}
Figure~\ref{fig:domain-graphsize} shows that CoverKG produces consistently smaller graphs across all corpora and backends, despite the F1 improvements above. This confirms that the compactness objective prunes redundant---rather than informative---elements: the extractor learns to emit fewer, higher-utility graph elements during construction.

\noindent\textbf{Regressions.}
The three cases where Base outperforms CoverKG are LightRAG/HotpotQA ($-$0.93), LightRAG/MuSiQue ($-$0.38), and HippoRAG2/NQ ($-$0.48). These regressions remain limited in absolute terms and occur in settings where the base extractor's more verbose output already aligns well with the backend's retrieval heuristic.

\begin{table*}[t]
  \caption{Retrieval recall (R@5, \%) on HippoRAG2. $\Delta$ and $\Delta$ (\%) denote gains over each respective base model. Best results per backbone are bolded.}
  \label{tab:hipporag2-r5}
  \centering
  \small
  \begin{tabularx}{\textwidth}{l YYYYY YY}
    \toprule
    \multirow{2}{*}{\textbf{Method}} &
    \multicolumn{2}{c}{\textbf{Single-hop}} &
    \multicolumn{3}{c}{\textbf{Multi-hop}} &
    \multicolumn{2}{c}{\textbf{Overall $\Delta$}} \\
    \cmidrule(lr){2-3} \cmidrule(lr){4-6} \cmidrule(l){7-8}
    & \textbf{NQ} & \textbf{PopQA} & \textbf{HotpotQA} & \textbf{2Wiki} & \textbf{MuSiQue} & \textbf{Total} & \textbf{Avg.} \\
    \midrule
    Qwen3-8B    & 99.30 & 99.20 & \textbf{87.25} & 74.73 & 59.68 & --- & --- \\
    SFT                & 99.40 & 99.20 & 86.60 & 74.50 & 59.83 & --- & --- \\
    CoverKG            & \textbf{99.40} & \textbf{99.30} & 87.05 & \textbf{76.63} & \textbf{60.71} & --- & --- \\
    $\Delta$           & +0.10 & +0.10 & $-$0.20 & +1.90 & +1.03 & \textbf{+2.93} & \textbf{+0.59} \\
    $\Delta$ (\%)      & +0.10 & +0.10 & $-$0.23 & +2.54 & +1.73 & \textbf{+4.24} & \textbf{+0.85} \\
    \midrule
    Qwen2.5-7B  & \textbf{99.50} & 99.20 & 88.65 & 78.67 & \textbf{61.48} & --- & --- \\
    AutoGraph-R1       & 99.40 & \textbf{99.20} & \textbf{88.90} & \textbf{78.83} & 61.31 & --- & --- \\
    $\Delta$           & $-$0.10 & 0.00 & +0.25 & +0.16 & $-$0.17 & +0.14 & +0.03 \\
    $\Delta$ (\%)      & $-$0.10 & 0.00 & +0.28 & +0.20 & $-$0.28 & +0.11 & +0.02 \\
    \bottomrule
  \end{tabularx}
  \vspace{-10pt}
\end{table*}

\subsection{Comparison with AutoGraph-R1}
\label{sec:autograph-comparison}

To compare with reinforcement learning methods driven by downstream RAG feedback, Table~\ref{tab:hipporag2-r5} reports top-5 supporting passage recall (R@5) on the official HippoRAG2 pipeline---the target retrieval architecture of AutoGraph-R1---for CoverKG and AutoGraph-R1 alongside their respective untrained backbones, isolating index retrieval quality from downstream Reader generation variance, while CoverKG's R@5 results on GraphRAG and LightRAG are reported in Table~\ref{tab:graphrag-r5} and Table~\ref{tab:lightrag-r5}.

Across the five benchmarks, CoverKG outperforms or matches SFT on every benchmark, with its largest gains over Qwen3-8B on 2Wiki (+1.90) and MuSiQue (+1.03).
Because Qwen2.5-7B starts with higher untrained recall on the multi-hop benchmarks than Qwen3-8B, we focus on relative gains over each backbone, where CoverKG improves by an average of 0.59 percentage points compared with only 0.03 for AutoGraph-R1.

On HippoRAG2, CoverKG reduces total serialized index size by 25.82\%, compared with 7.35\% for AutoGraph-R1, yielding a smaller index on all four corpora; per-corpus sizes for AutoGraph-R1 (Table~\ref{tab:autograph-size}) and for CoverKG across all three backends (Table~\ref{tab:app-storage-footprint-detailed}) are detailed in Appendix~\ref{app:storage-detail}.

Overall, these results demonstrate that CoverKG's label-free, construction-time supervision achieves stronger retrieval gains and substantially higher graph compression without requiring downstream QA labels.

\begin{wraptable}[14]{r}{0.45\linewidth}
  \vspace{-10pt} 
  \centering
  \small 
  \renewcommand{\arraystretch}{1.1}

  \setlength{\abovecaptionskip}{0pt}
  \setlength{\belowcaptionskip}{2pt}

  \caption{Index topology on the GraphRAG-Bench Medical domain corpora.}
  \label{tab:domain-indexing}

  \definecolor{groupgray}{gray}{0.90}
  \setlength{\tabcolsep}{3pt}

  \begin{tabularx}{\linewidth}{%
    >{\hsize=1.4\hsize\raggedright\arraybackslash}X
    R{0.8}
    R{0.8}
  }
    \toprule
    \textbf{Metric} & \textbf{Base} & \textbf{CoverKG} \\
    \midrule

    \rowcolor{groupgray}
    \multicolumn{3}{l}{\textit{GraphRAG}} \\
    Nodes             & 3277  & 999   \\
    Edges             & 3168  & 81    \\
    Average Degree    & 1.930 & 0.162 \\
    Avg. Clust. Coeff & 0.340 & 0.067 \\

    \addlinespace[2pt]
    \rowcolor{groupgray}
    \multicolumn{3}{l}{\textit{HippoRAG2}} \\
    Nodes             & 8132  & 4921  \\
    Edges             & 86956 & 30082 \\
    Average Degree    & 21.14 & 12.23 \\
    Avg. Clust. Coeff & 0.474 & 0.547 \\
    \bottomrule
  \end{tabularx}
  \vspace{-8pt}
\end{wraptable}

\subsection{Domain-Level Evaluation}
\label{sec:domain-evaluation}

To validate generalization, we evaluate on the Medical domain of GraphRAG-Bench~\citep{xiang2026graphragbench}, an independent benchmark that assesses both graph construction quality and generation quality across four question types. Table~\ref{tab:domain-indexing} reports the resulting index topology; Table~\ref{tab:domain-generation} reports generation quality.

\noindent\textbf{Index topology.}
Table~\ref{tab:domain-indexing} quantifies the structural compression on GraphRAG-Bench. Under GraphRAG, CoverKG reduces node count by 70\% (3277$\to$999) and edge count by 97\% (3168$\to$81), yielding a far sparser index. Under HippoRAG2, reductions are 40\% for nodes (8132$\to$4921) and 65\% for edges (86956$\to$30082). 


\noindent\textbf{Generation quality.}
Table~\ref{tab:domain-generation} shows that CoverKG improves generation quality on the majority of metrics despite the dramatic graph compression. Under GraphRAG, CoverKG leads on 7 of 9 metrics; the largest gains appear on structured tasks such as Contextual Summarization Cov. (+2.29) and Complex Reasoning ROUGE-L (+1.37). Under HippoRAG2, CoverKG leads on 8 of 9 metrics, with the largest gain on Faithfulness (+2.02). The regressions concentrate on Creative Generation ACC ($-$0.17 for GraphRAG, $-$1.47 for HippoRAG2) and GraphRAG Creative Generation Cov. ($-$1.70): creative open-ended tasks benefit from breadth of context rather than the focused, factual coverage that CoverKG optimizes. These results reinforce the main-experiment finding: CoverKG achieves quality improvement and graph compression simultaneously.

\begin{table}[t]
  \caption{Medical-domain generation quality on GraphRAG-Bench. ACC: answer correctness; Cov.: coverage; Faith.: faithfulness. Best result per backend and metric is bolded.}
  \label{tab:domain-generation}
  \centering
  \small
  \definecolor{groupgray}{gray}{0.90}

  \setlength{\tabcolsep}{2pt}

  \begin{tabularx}{\linewidth}{%
    @{\hspace{4pt}}
    >{\hsize=1.2\hsize\raggedright\arraybackslash}X
    R{0.8}R{1.2}
    R{0.8}R{1.2}
    R{0.9}R{0.9}
    R{0.9}R{0.9}R{1.2}
    @{}
  }
    \toprule
    \multirow{2}{*}{\textbf{Extractor}}
      & \multicolumn{2}{c}{\textbf{Fact Retrieval}}
      & \multicolumn{2}{c}{\textbf{Complex Reasoning}}
      & \multicolumn{2}{c}{\textbf{Contextual Summ.}}
      & \multicolumn{3}{c}{\textbf{Creative Gen.}} \\
    \cmidrule(lr){2-3}
    \cmidrule(lr){4-5}
    \cmidrule(lr){6-7}
    \cmidrule(lr){8-10}

      & \textbf{ACC}
      & \textbf{ROUGE-L}
      & \textbf{ACC}
      & \textbf{ROUGE-L}
      & \textbf{ACC}
      & \textbf{Cov.}
      & \textbf{ACC}
      & \textbf{Cov.}
      & \textbf{Faith.} \\
    \midrule

    \rowcolor{groupgray}
    \multicolumn{10}{@{}l@{}}{\hspace*{4pt}\textit{GraphRAG}} \\
    Base
      & 65.98
      & 31.76
      & 71.05
      & 26.39
      & 72.22
      & 49.69
      & \textbf{63.06}
      & \textbf{39.82}
      & 40.32 \\
    CoverKG
      & \textbf{66.23}
      & \textbf{32.97}
      & \textbf{71.56}
      & \textbf{27.76}
      & \textbf{73.50}
      & \textbf{51.98}
      & 62.89
      & 38.12
      & \textbf{41.57} \\

    \addlinespace[2pt]
    \rowcolor{groupgray}
    \multicolumn{10}{@{}l@{}}{\hspace*{4pt}\textit{HippoRAG2}} \\
    Base
      & 70.52
      & 37.20
      & 73.78
      & 32.90
      & 78.72
      & 60.84
      & \textbf{73.93}
      & 58.55
      & 43.12 \\
    CoverKG
      & \textbf{71.47}
      & \textbf{37.25}
      & \textbf{74.07}
      & \textbf{33.72}
      & \textbf{79.00}
      & \textbf{61.72}
      & 72.46
      & \textbf{59.09}
      & \textbf{45.14} \\
    \bottomrule
  \end{tabularx}
\end{table}

\subsection{Ablation Study}
\label{sec:ablation}

\begin{table*}[t]
  \caption{Reward ablations on GraphRAG (token-level F1), with all other training settings fixed.}
  \label{tab:reward-ablation}
  \centering
  \small
  \begin{tabular}{lccccc}
    \hline
    Variant & \textbf{NQ} & \textbf{PopQA} & \textbf{HotpotQA} & \textbf{2Wiki} & \textbf{MuSiQue} \\
    \hline
    CoverKG     & \textbf{13.73} & \textbf{20.05} & \textbf{14.72} & \textbf{12.28} & \textbf{8.80} \\
    \; w/o Compactness & 13.27 & 19.12 & 14.44 & 11.97 & 8.65 \\
    \; w/o Coverage    & 12.27 & 18.32 & 13.79 & 11.56 & 8.38 \\
    \hline

  \end{tabular}
\end{table*}

Table~\ref{tab:reward-ablation} addresses RQ2: we train the extractor with one reward component removed and evaluate the resulting graph on GraphRAG. Removing the coverage term causes the larger degradation: an average drop of 1.05~F1 across benchmarks (largest on PopQA: $-$1.73). Without the coverage signal, the extractor produces graphs with insufficient semantic coverage, leaving key source sentences with no matching element in the index, so the evidence is never retrievable regardless of the backend. Removing the compactness term causes a smaller but consistent drop of 0.43~F1 on average (largest on PopQA: $-$0.93); without compactness, the extractor emits redundant elements that inflate the graph and introduce retrieval noise, diluting the relevant evidence among near duplicates.
\begin{wrapfigure}[16]{r}{0.50\linewidth}
  \centering
  \includegraphics[width=0.98\linewidth]{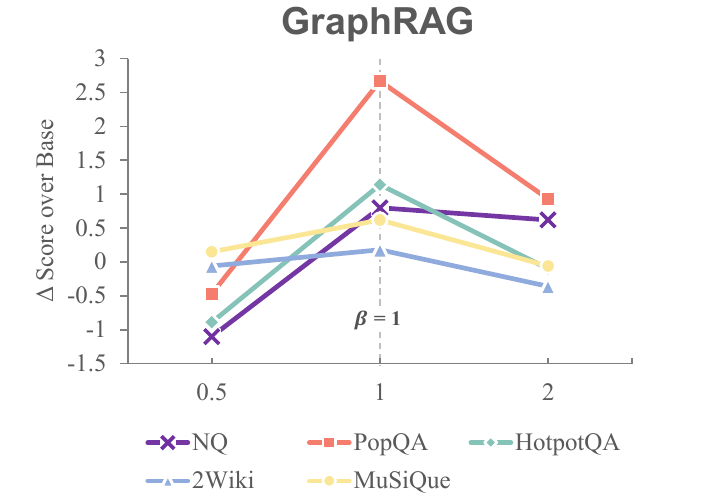}
  \caption{Downstream QA performance as the balance parameter $\beta$ varies.}
  \Description{Line chart for the GraphRAG backend showing the change in F1 score over the Base extractor for five QA benchmarks as the balance parameter beta varies over 0.5, 1, and 2; all five curves peak at beta equals 1.}
  \label{fig:beta-sweep}
\end{wrapfigure}
The full dual-objective reward outperforms both ablations on every benchmark: the two objectives address complementary failure modes (omission vs.\ redundancy), and neither subsumes the other.

On GraphRAG, the total serialized index grows from 23.32\,MB to 61.42\,MB when compactness is removed and shrinks to 12.86\,MB when coverage is removed (Table~\ref{tab:ablation-size}).

\noindent\textbf{Effect of $\beta$.}
Figure~\ref{fig:beta-sweep} traces the coverage--compactness tradeoff as $\beta$ varies over $\{0.5,1,2\}$. A value of $\beta{<}1$ over-penalizes subgraph size at the expense of coverage, producing sparse structures that omit bridging entities essential for multi-hop reasoning and consequently degrading F1. Setting $\beta{>}1$ overweights coverage and permits some redundancy without corresponding downstream gain. The balanced setting $\beta{=}1$ achieves the best overall performance, indicating that equal emphasis on both objectives is optimal for the RAG extraction setting.

\subsection{Efficiency Analysis}
\label{sec:efficiency}

RQ3 asks whether the construction-time reward translates into more efficient storage at deployment. Our experiments confirm this. On the main QA benchmarks, Figure~\ref{fig:domain-graphsize} shows that CoverKG consistently reduces node and edge counts across all corpora and backends. 
Specifically, the average node reduction reaches 57\%, 71\%, and 16\% for GraphRAG, LightRAG, and HippoRAG2, respectively, while the corresponding edge reduction amounts to 90\%, 89\%, and 31\%. 

\noindent\textbf{Serialized storage footprint.}
To quantify the end-to-end deployment cost, Table~\ref{tab:app-storage-footprint-detailed} in Appendix~\ref{app:storage-detail} reports the serialized file size of each deduplicated graph index across the four QA corpora. Specifically, we measure the combined size of the entity and relationship Parquet files for GraphRAG, the unified GraphML file for LightRAG, and the serialized Pickle file for HippoRAG2. CoverKG reduces the total storage footprint by 57\% under GraphRAG (54.48$\to$23.32\,MB), 76\% under LightRAG (212.73$\to$50.48\,MB), and 26\% under HippoRAG2 (158.98$\to$117.93\,MB). These reductions compound with the structural compression reported in Figure~\ref{fig:domain-graphsize}: fewer elements translate directly into smaller on-disk artifacts. Notably, SFT alone yields modest storage savings (11\% for GraphRAG, 42\% for LightRAG, 11\% for HippoRAG2), whereas the CoverKG reward produces substantially larger reductions on every backend, confirming that compactness-aware optimization achieves storage efficiency beyond what format-level supervision provides.

Critically, this compression is achieved without sacrificing downstream quality. Tables~\ref{tab:main-results} and~\ref{tab:domain-generation} show that F1 and generation metrics improve simultaneously, confirming that the pruned elements were redundant rather than informative. Unlike the post-hoc canonicalization strategies discussed in \S\ref{sec:related}, the compactness objective achieves this compression at training time: the extractor learns to emit fewer, higher-utility elements during construction itself.

\section{Conclusion}
\label{sec:conclusion}

We introduced CoverKG, a framework that provides a construction-time training signal for LLM-based graph extraction in knowledge-graph-based RAG pipelines. By decomposing index quality into coverage and compactness and computing a per-chunk reward from their harmonic combination, CoverKG enables reinforcement learning to optimize the extractor without relying on downstream QA accuracy or gold graphs.
Experiments across three structurally distinct backends and five QA benchmarks confirm that CoverKG improves accuracy on 12 of 15 configurations (up to $+8.97$ F1) while reducing graph nodes by 48\% and edges by 70\% on average, and domain-level evaluation on GraphRAG-Bench further demonstrates simultaneous gains in generation quality and graph compression.
Future work can further explore this formulation not only as a training objective, but also as a general benchmark for evaluating graph quality.

\subsection*{Reproducibility statement}
We support reproducibility by documenting the reward formulation and training procedure in Sections~\ref{sec:reward} and~\ref{sec:grpo-training}, and by reporting the datasets, model choices, reward hyperparameters, and evaluation metrics in Section~\ref{sec:experimental-setup}.
Appendix~\ref{app:method-details} details marginal computation and the GRPO objective. Appendix~\ref{app:implementation} provides the training hyperparameters, compute environment, and backend configurations, while Appendix~\ref{app:case-studies} provides a worked qualitative example.
The public datasets, models, and evaluation frameworks used in the experiments are identified and cited in the paper.

\subsubsection*{Acknowledgments}
The research was supported by Shanghai Artificial Intelligence Laboratory.

\bibliography{paper}
\bibliographystyle{iclr2027_conference}

\appendix
\clearpage
\section{Additional Method Details}
\label{app:method-details}

\subsection{Efficient Marginal Computation}
\label{app:marginals}

A naive evaluation of all $n$ leave-one-out marginals costs $O(mn^2)$ over $m$ source sentences. The $\max$ structure of Eq.~\eqref{eq:cover} admits an exact one-pass computation.

\begin{proposition}[Exact $O(mn)$ marginals]
\label{prop:oncemn}
All $n$ marginals $\Delta_j$ are computed exactly in $O(mn)$ time and $O(m+n)$ auxiliary space. For each element $e_j$, its marginal contribution is the weighted decrease in sentence-level coverage caused by removing that element:
\begin{equation}
  \begin{aligned}
  \Delta_j
  &= \Gamma(E_c) - \Gamma(E_c \setminus \{e_j\}) \\
  &= \sum_{i=1}^{m} w_i
     \left[\phi(s_i;E_c)-\phi(s_i;E_c\setminus\{e_j\})\right].
  \end{aligned}
  \label{eq:marginal-closed}
\end{equation}
A per-sentence term can be nonzero only when removing $e_j$ changes its strongest alignment. Recording each sentence's top-two thresholded alignments therefore evaluates all marginals in a single pass over the similarity matrix.
\end{proposition}
\noindent This form is directly interpretable: an element is useful only to the extent that its removal lowers source-sentence coverage, so merely matching coverage already supplied by another element contributes nothing.

\subsection{GRPO Objective}
\label{app:grpo-objective}

We detail the policy optimization procedure summarized in \S\ref{sec:grpo-training}. GRPO~\citep{shao2024deepseekmath} replaces a learned value network with group relative baselines. For each chunk $c$, we sample a group of $G$ candidate extractions $\{E_c^{(1)},\ldots,E_c^{(G)}\}$ from $\pi_{\theta_{\mathrm{old}}}$, score each with Eq.~\eqref{eq:reward}, and normalize within the group to obtain advantages:
\begin{equation}
  \hat{A}^{(g)} =
  \frac{R\left(c,E_c^{(g)}\right)- \mathrm{mean}_{g'} R\left(c,E_c^{(g')}\right)}
       {\mathrm{std}_{g'} R\left(c,E_c^{(g')}\right) + \delta_A}.
  \label{eq:advantage}
\end{equation}
Here, $\delta_A>0$ is a numerical stabilizer for advantage normalization. The reward is defined at the sequence level, so all tokens of a candidate share its advantage. Let $o^{(g)}$ denote the token sequence of the $g$-th candidate. The per-token importance ratio is
\begin{equation}
r^{(g)}_t(\theta)=\pi_\theta(o^{(g)}_t\mid c,o^{(g)}_{<t})/\pi_{\theta_{\mathrm{old}}}(o^{(g)}_t\mid c,o^{(g)}_{<t}),
\end{equation}
and CoverKG minimizes the clipped GRPO objective:
\begin{equation}
\begin{aligned}
  \mathcal{L}(\theta) ={}&
  -\,\mathbb{E}_{c,\{E_c^{(g)}\}}\!\left[
    \frac{1}{G}\sum_{g=1}^{G}\frac{1}{|o^{(g)}|}\sum_{t}
    \min\!\big( r^{(g)}_t \hat{A}^{(g)}, \right.\\
    &\left. \qquad\ \mathrm{clip}(r^{(g)}_t, 1{-}\varepsilon, 1{+}\varepsilon)\,\hat{A}^{(g)}\big)
  \right] \\
  &+\ \lambda_{\mathrm{KL}}\, D_{\mathrm{KL}}\!\big(\pi_\theta \,\Vert\, \pi_{\mathrm{ref}}\big),
\end{aligned}
\label{eq:grpo}
\end{equation}
where $\varepsilon$ is the clipping range and $\lambda_{\mathrm{KL}}$ penalizes drift from the reference policy $\pi_{\mathrm{ref}}$ (the SFT initialization). The diagnostic components are locally interpretable, while optimization uses their sequence-level aggregate. Training settings are reported in Appendix~\ref{app:training-config}.

\section{Additional Experimental Setup}
\label{app:implementation}

\subsection{Training Configuration}
\label{app:training-config}

We train the Qwen3-8B extractor with LoRA adapters~\citep{hu2022lora} in both stages. SFT provides a structurally valid initialization for GRPO. Table~\ref{tab:app-training-config} lists the optimization hyperparameters and compute environment; training data, model choices, and reward hyperparameters are described in \S\ref{sec:experimental-setup}.

\begin{table}[htbp]
  \centering
  \caption{Training hyperparameters and compute environment.}
  \label{tab:app-training-config}
  \begin{tabular}{lll}
    \toprule
    \textbf{Stage} & \textbf{Setting} & \textbf{Value} \\
    \midrule
    \multirow{5}{*}{SFT}
      & LoRA rank & 16 \\
      & LoRA $\alpha$ & 32 \\
      & Learning rate & $5.0\times10^{-5}$ \\
      & Effective batch size & 256 \\
      & Training epochs & 2 \\
    \midrule
    \multirow{5}{*}{GRPO}
      & LoRA rank & 64 \\
      & Training batch size & 128 \\
      & Mini-batch size & 64 \\
      & Learning rate & $1.0\times10^{-5}$ \\
      & Rollout group size $G$ & 16 \\
    \midrule
    Both & GPUs & $8\times$ NVIDIA A100-SXM4-80GB \\
    \bottomrule
  \end{tabular}
\end{table}

\subsection{Graph-RAG Backend Configurations}
\label{app:backend-configurations}

Table~\ref{tab:app-backend-configs} presents YAML-style representations of
the configurations used for index construction and retrieval with GraphRAG,
LightRAG, and HippoRAG2.  All three backends use
deterministic LLM decoding (temperature $0$) and, where preprocessing is
performed by the backend, chunks of 1,200 tokens with a 100-token overlap.
The value \texttt{null} denotes the backend's built-in prompt, and parameters
not listed retain their upstream defaults.

\begin{table}[!t]
  \caption{Backend configurations used in the experiments, represented in YAML format.}
  \label{tab:app-backend-configs}
\begin{minipage}[t]{0.485\linewidth}
\vspace{0pt}
\begin{lstlisting}[style=yamlconfig,
      breakatwhitespace=false,
      escapeinside={(*@}{@*)}]
graphrag:
  temperature: 0  # Deterministic decoding.

  # ========== Indexing ==========
  build:
    # Chunking
    chunking:
      type: tokens  # tokens/sentences/paragraphs
      size: 1200  # Tokens per chunk.
      overlap: 100  # Overlapping tokens.
      encoding_model: o200k_base

    # Entity and relationship extraction
    extract_graph:
      completion_model_id: default_completion_model
      prompt: null  # Use the built-in prompt.
      max_tokens: 4096
      entity_types:
        - organization
        - person
        - geo
        - event
      max_gleanings: 0

    # Entity-description summarization
    summarize_descriptions:
      completion_model_id: default_completion_model
      prompt: null  # Use the built-in prompt.
      max_length: 500
      max_tokens: 500
      max_input_tokens: 4000

    # Text embedding
    embed_text:
      embedding_model_id: default_embedding_model
      batch_size: 16
      batch_max_tokens: 8191
      names:
        - entity_description

  # ========== Querying ==========
  query:
    mode: local  # local/global

    # Local search
    local_search:
      completion_model_id: default_completion_model
      embedding_model_id: default_embedding_model
      prompt: null  # Use the built-in prompt.
      text_unit_prop: 0.5
      community_prop: 0.0
      conversation_history_max_turns: 5
      top_k_entities: 10
      top_k_relationships: 10
      max_context_tokens: 12000

\end{lstlisting}
\end{minipage}
\hfill
\begin{minipage}[t]{0.485\linewidth}
\vspace{0pt}
\begin{lstlisting}[style=yamlconfig,breakatwhitespace=false,escapeinside={(*@}{@*)}]
lightrag:
  temperature: 0  # Deterministic decoding.

  # ========== Indexing ==========
  build:
    chunk_token_size: 1200
    chunk_overlap_token_size: 100
    entity_extract_max_gleaning: 0
    entity_extract_max_tokens: 4096
    summary_output_max_tokens: 600
    max_parallel_insert: 25
    staged_merge_checkpoint_size: 200
    top_k: 40
    chunk_top_k: 20
    addon_params: {}

  # ========== Querying ==========
  query:
    mode: hybrid  # local/global/hybrid/naive/mix
    top_k: 40
    chunk_top_k: 20
    max_entity_tokens: 6000
    max_relation_tokens: 8000
    max_total_tokens: 30000
    response_type: "Single Sentence"

hipporag:
  # ========== Indexing ==========
  build:
    # Preprocessing and chunking
    preprocess_chunk_func: by_token  # by_token/by_word
    preprocess_chunk_max_token_size: 1200
    preprocess_chunk_overlap_token_size: 100

    # Graph construction
    synonymy_edge_topk: 2047
    synonymy_edge_query_batch_size: 1000
    synonymy_edge_key_batch_size: 10000
    synonymy_edge_sim_threshold: 0.8
    graph_edge_batch_size: 50000

    # LLM and PPR
    max_new_tokens: 2048
    temperature: 0
    passage_node_weight: 0.05

  # ========== Querying ==========
  query:
    mode: hipporag  # hipporag/dpr
    linking_top_k: 5
    retrieval_top_k: 200
    damping: 0.5
    qa_top_k: 5
    max_new_tokens: 2048
    temperature: 0
    max_retry_attempts: 5
    batch_size: 20
    num_workers: 20
(*@\strut@*)
(*@\strut@*)
(*@\strut@*)
    
\end{lstlisting}
\end{minipage}
\end{table}
\FloatBarrier

\section{Analysis by Task Type}
\label{app:task-profile}

We further analyze the results in Table~\ref{tab:main-results} by task regime.
CoverKG benefits both task regimes, with mean gains over Base of +2.28~F1 on single-hop tasks and +0.94~F1 on multi-hop tasks across backends. The higher single-hop mean is driven primarily by the +8.97~F1 gain on LightRAG/PopQA, while gains occur in seven of nine multi-hop backend--benchmark cells.

\subsection{Supporting Passage Retrieval Recall}
\label{app:retrieval-recall}

Tables~\ref{tab:graphrag-r5} and~\ref{tab:lightrag-r5} report supporting passage retrieval recall for GraphRAG and LightRAG across the same benchmarks. These results complete the CoverKG retrieval results. The Average column reports the mean of the five benchmark-level gains.

\begin{table*}[t]
  \caption{Retrieval recall (R@5, \%) on GraphRAG. $\Delta$ and $\Delta$ (\%) denote gains over each respective base model. Best results per backbone are bolded.}
  \label{tab:graphrag-r5}
  \centering
  \small
  \setlength{\tabcolsep}{4pt}
  \begin{tabularx}{\textwidth}{lYYYYYY}
    \toprule
    \multirow{2}{*}{\textbf{Method}} &
    \multicolumn{2}{c}{\textbf{Single-hop}} &
    \multicolumn{3}{c}{\textbf{Multi-hop}} &
    \multirow{2}{*}{\textbf{Average}} \\
    \cmidrule(lr){2-3} \cmidrule(lr){4-6}
    & \textbf{NQ} & \textbf{PopQA} & \textbf{HotpotQA} & \textbf{2Wiki} & \textbf{MuSiQue} & \\
    \midrule
    Qwen3-8B      & 76.20 & 80.80 & 64.00 & \textbf{68.95} & 43.27 & --- \\
    SFT           & \textbf{91.90} & \textbf{92.10} & 56.85 & 40.88 & 37.71 & --- \\
    CoverKG       & 83.80 & 90.80 & \textbf{74.85} & 60.28 & \textbf{45.73} & --- \\
    $\Delta$      & $+7.60$ & $+10.00$ & $+10.85$ & $-8.67$ & $+2.46$ & $+4.45$ \\
    $\Delta$ (\%) & $+9.97$ & $+12.38$ & $+16.95$ & $-12.57$ & $+5.69$ & $+6.48$ \\
    \bottomrule
  \end{tabularx}
\end{table*}

\begin{table*}[t]
  \caption{Retrieval recall (R@5, \%) on LightRAG. $\Delta$ and $\Delta$ (\%) denote gains over each respective base model. Best results per backbone are bolded.}
  \label{tab:lightrag-r5}
  \centering
  \small
  \setlength{\tabcolsep}{4pt}
  \begin{tabularx}{\textwidth}{lYYYYYY}
    \toprule
    \multirow{2}{*}{\textbf{Method}} &
    \multicolumn{2}{c}{\textbf{Single-hop}} &
    \multicolumn{3}{c}{\textbf{Multi-hop}} &
    \multirow{2}{*}{\textbf{Average}} \\
    \cmidrule(lr){2-3} \cmidrule(lr){4-6}
    & \textbf{NQ} & \textbf{PopQA} & \textbf{HotpotQA} & \textbf{2Wiki} & \textbf{MuSiQue} & \\
    \midrule
    Qwen3-8B      & 88.80 & 43.60 & 71.55 & 62.48 & 44.93 & --- \\
    SFT           & 88.30 & 53.10 & 24.20 & 8.77  & 20.39 & --- \\
    CoverKG       & \textbf{90.80} & \textbf{83.20} & \textbf{71.80} & \textbf{66.13} & \textbf{45.61} & --- \\
    $\Delta$      & $+2.00$ & $+39.60$ & $+0.25$ & $+3.65$ & $+0.68$ & $+9.24$ \\
    $\Delta$ (\%) & $+2.25$ & $+90.83$ & $+0.35$ & $+5.84$ & $+1.51$ & $+20.16$ \\
    \bottomrule
  \end{tabularx}
\end{table*}
\FloatBarrier

\section{Detailed Storage Footprint}
\label{app:storage-detail}

\begin{table}[!htb]
  \caption{Serialized graph index size (MB) compared across backends and training methods on each evaluation corpus. NQ and PopQA share the same underlying corpus 2021 Wikipedia. Lower values indicate less storage overhead.}
  \label{tab:app-storage-footprint-detailed}
  \centering
  \small
  \begin{tabularx}{\textwidth}{YYYYYYY}
    \toprule
    \textbf{Method} & \textbf{Extractor} & \textbf{2021Wiki} & \textbf{HotpotQA} & \textbf{2Wiki} & \textbf{MuSiQue} & \textbf{Total} \\
    \midrule
             & Base    & 11.68 & 14.33 & 9.47 & 18.99 & 54.48 \\
    GraphRAG & SFT     & 12.05 & 12.82 & 5.71 & 17.90 & 48.48 \\
             & CoverKG & 5.97 & 6.23 & 3.49 & 7.64 & 23.32 \\
    \hline
             & Base    & 52.02 & 59.20 & 31.46 & 70.04 & 212.73 \\
    LightRAG & SFT     & 46.31 & 27.73 & 9.21 & 39.23 & 122.49 \\
             & CoverKG & 15.98 & 11.81 & 7.72 & 14.98 & 50.48 \\
    \hline
             & Base    & 35.89 & 42.21 & 31.12 & 49.76 & 158.98 \\
    HippoRAG2 & SFT     & 30.27 & 38.36 & 27.66 & 44.56 & 140.86 \\
             & CoverKG & 25.55 & 31.80 & 23.66 & 36.92 & 117.93 \\
    \hline
  \end{tabularx}
\end{table}

Table~\ref{tab:app-storage-footprint-detailed} provides the corpus-level storage measurements discussed in \S\ref{sec:efficiency}.

\subsection{Storage Footprint of Reward Ablations}
\label{app:ablation-size}

Table~\ref{tab:ablation-size} reports the serialized index sizes for the GraphRAG reward ablations in Table~\ref{tab:reward-ablation}. Relative to the full CoverKG reward (23.32\,MB in Table~\ref{tab:app-storage-footprint-detailed}), removing compactness increases the total size to 61.42\,MB. Removing coverage reduces it to 12.86\,MB.

\begin{table}[!htb]
  \caption{Serialized graph index size (MB) of reward ablation on GraphRAG across the four evaluation corpora. NQ and PopQA share the same underlying corpus 2021 Wikipedia.}
  \label{tab:ablation-size}
  \centering
  \small
  \begin{tabularx}{\textwidth}{lYYYYY}
    \toprule
    \textbf{Variant} & \textbf{2021Wiki} & \textbf{HotpotQA} & \textbf{2Wiki} & \textbf{MuSiQue} & \textbf{Total} \\
    \midrule
    w/o Compactness & 12.60 & 17.72 & 7.88 & 23.22 & 61.42 \\
    w/o Coverage    & 2.72  & 3.71  & 2.26 & 4.17  & 12.86 \\
    \bottomrule
  \end{tabularx}
\end{table}

\subsection{Storage Comparison with AutoGraph-R1}
\label{app:autograph-size}

Table~\ref{tab:autograph-size} reports the per-corpus serialized HippoRAG2 index sizes for AutoGraph-R1 and its base model.

\begin{table}[!htb]
  \caption{Serialized graph index size (MB) of Qwen2.5-7B-Instruct and AutoGraph-R1 on HippoRAG2 across the four evaluation corpora. NQ and PopQA share the same underlying corpus 2021 Wikipedia.}
  \label{tab:autograph-size}
  \centering
  \small
  \begin{tabularx}{\textwidth}{lYYYYY}
    \toprule
    \textbf{Method} & \textbf{2021Wiki} & \textbf{HotpotQA} & \textbf{2Wiki} & \textbf{MuSiQue} & \textbf{Total} \\
    \midrule
    Qwen2.5-7B-Instruct & 30.45 & 38.54 & 28.47 & 45.31 & 142.77 \\
    AutoGraph-R1     & \textbf{28.53} & \textbf{35.50} & \textbf{26.36} & \textbf{41.89} & \textbf{132.28} \\
    $\Delta$        & $-1.92$ & $-3.04$ & $-2.11$ & $-3.42$ & $-10.49$ \\
    $\Delta$ (\%)       & $-6.31$ & $-7.89$ & $-7.41$ & $-7.55$ & $-7.35$ \\
    \bottomrule
  \end{tabularx}
\end{table}

\section{Case Studies}
\label{app:case-studies}

This section presents a qualitative case study illustrating how GRPO training
can produce a more compact extracted graph while preserving the information
needed for downstream question answering. We select question
\texttt{qa\_466} from the NQ dataset, processed by LightRAG. The question is
grounded in the Wikipedia article ``New Jersey Drive'', represented by a single
chunk (64 tokens, 283 characters). The base model \texttt{Qwen3-8B} and \texttt{Qwen3-8B-GRPO} receive the same chunk.

\subsection{Question}
\label{app:case-question}

\begin{quote}\small
\textbf{Question:} what is the movie new jersey drive about \\
\textbf{Gold answer:} joy riding black teenagers in 1990s Newark, New Jersey
\end{quote}

\subsection{Source Text}
\label{app:case-source}

The following chunk is the source text associated with the question above in the NQ corpus:

\begin{quote}\small
New Jersey Drive is a 1995 crime drama film about joy riding black teenagers in
1990s Newark, New Jersey, then known as the ``car theft capital of the
world''. The film was written and directed by Nick Gomez. The executive
producer was Spike Lee. Roger Ebert gave the film three stars.
\end{quote}

\subsection{Extraction Results}
\label{app:case-extraction}

Tables~\ref{tab:case-entities} and~\ref{tab:case-relations} compare the
entities and relationships extracted from the same source chunk by the two
models. The base model produces 5 entities and 4 relationships, while Qwen3-8B-GRPO produces 4 entities and 2 relationships.

Importantly, the reduction in the size of the graph does not remove the evidence required to answer the question. The Base, SFT, and CoverKG all extract nodes containing the answer-relevant information about \emph{New Jersey Drive}.

\begin{table}[t]
  \caption{Entities extracted by LightRAG from the same chunk under the base
  and Qwen3-8B-GRPO. Rows shaded in \colorbox{gray!15}{gray} are present
  only in the base model's output.}
  \label{tab:case-entities}
  \centering\small
  \setlength{\tabcolsep}{4pt}
  \begin{tabularx}{\linewidth}{@{}
  >{\centering\arraybackslash}p{0.05\linewidth}
  >{\raggedright\arraybackslash}p{0.20\linewidth}
  >{\raggedright\arraybackslash}p{0.12\linewidth}
  L
@{}}
    \toprule
    \textbf{\#} & \textbf{Entity Name} & \textbf{Type} & \textbf{Description} \\
    \midrule
    \multicolumn{4}{l}{\textit{Qwen3-8B (base model) --- 5 entities}} \\
    \midrule
    1 & New Jersey Drive & Content & 1995 crime drama film about joy riding black teenagers in 1990s Newark \\
    2 & Nick Gomez & Person & Writer and director of the film \\
    3 & Spike Lee & Person & Executive producer of the film \\
    4 & Roger Ebert & Person & Film critic; gave the film three stars \\
    \rowcolor{gray!15}
    5 & Newark & Location & City in New Jersey; ``car theft capital'' in the 1990s \\
    \midrule
    \multicolumn{4}{l}{\textit{Qwen3-8B-GRPO --- 4 entities}} \\
    \midrule
    1 & New Jersey Drive & Content & 1995 crime drama film about joy riding black teenagers in 1990s Newark \\
    2 & Nick Gomez & Person & Wrote and directed the film \\
    3 & Spike Lee & Person & Executive producer of the film \\
    4 & Roger Ebert & Person & Gave the film three stars \\
    \bottomrule
  \end{tabularx}
\end{table}

\begin{table}[t]
  \caption{Relationships extracted by LightRAG from the same source chunk.
  Rows shaded in \colorbox{gray!15}{gray} are present only in the base model's
  output.}
  \label{tab:case-relations}
  \centering\small
  \setlength{\tabcolsep}{4pt}
  \begin{tabularx}{\linewidth}{@{}
  >{\centering\arraybackslash}p{0.05\linewidth}
  >{\raggedright\arraybackslash}p{0.18\linewidth}
  >{\raggedright\arraybackslash}p{0.18\linewidth}
  >{\raggedright\arraybackslash}p{0.22\linewidth}
  L
@{}}
    \toprule
    \textbf{\#} & \textbf{Source} & \textbf{Target} & \textbf{Keyword} & \textbf{Description} \\
    \midrule
    \multicolumn{5}{l}{\textit{Qwen3-8B (base model) --- 4 relationships}} \\
    \midrule
    1 & New Jersey Drive & Nick Gomez & written\_by, directed\_by & Written and directed by Gomez \\
    2 & New Jersey Drive & Spike Lee & executive\_produced\_by & Executive produced by Lee \\
    \rowcolor{gray!15}
    3 & New Jersey Drive & Roger Ebert & reviewed\_by & Reviewed by Ebert \\
    \rowcolor{gray!15}
    4 & Newark & New Jersey Drive & set\_in & Set in Newark, New Jersey \\
    \midrule
    \multicolumn{5}{l}{\textit{Qwen3-8B-GRPO --- 2 relationships}} \\
    \midrule
    1 & Nick Gomez & New Jersey Drive & Writing, Directing & Wrote and directed the film \\
    2 & Spike Lee & New Jersey Drive & Executive Production & Executive producer of the film \\
    \bottomrule
  \end{tabularx}
\end{table}

\begin{table*}[t]
  \caption{Top-ranked retrieval results for \texttt{qa\_466} using LightRAG. ``Evidence Retrieved'' indicates whether the retrieved context
  contains evidence supporting the gold answer. Underlined entities are   malformed nodes whose
  descriptions repeat extraction-prompt text.}

  \label{tab:case-retrieval}
  \centering\small
  \setlength{\tabcolsep}{4pt}
  \renewcommand{\tabularxcolumn}[1]{m{#1}}
  \begin{tabularx}{\linewidth}{@{}
    >{\raggedright\arraybackslash}m{0.06\linewidth}
    >{\centering\arraybackslash}m{0.17\linewidth}
    XX@{}}
    \toprule
    \textbf{Extractor} & \textbf{Evidence Retrieved} &
    \textbf{Retrieved Entities} &
    \textbf{Retrieved Chunks} \\
    \midrule
    Base & No &
    \underline{Kashmir}, \underline{Entity}, \underline{Ingle},
    \underline{Greg}, event, social media &
    Metro; County Route 549; West Side Story; Golden Gate Bridge \\
    \addlinespace
    SFT & No &
    North Carolina Highway 225; County Route 549; US 9W; aired\_on &
    County Route 549; The Aura; High\&Low The Movie; U.S. Route 1 \\
    \addlinespace
    CoverKG & Yes &
    \textbf{New Jersey Drive}; 500 Days of Summer; Airport; Evan Almighty &
    \textbf{New Jersey Drive}; Napoleon Dynamite; The Deer Hunter; Forrest Gump \\
    \bottomrule
  \end{tabularx}
\end{table*}

\subsection{Retrieval Context}
\label{app:case-retrieval}

We next examine whether the differences in graph extraction affect the context
retrieved for downstream answer generation. Table~\ref{tab:case-retrieval}
shows the top-ranked entities and chunks returned by LightRAG 
for \texttt{qa\_466}. For additional context, we also report retrieval results
from SFT.

All three models retrieve some irrelevant content because the query term
``drive'' matches many entities associated with roads and highways. Although all three models extract evidence-bearing nodes for \emph{New Jersey Drive}, only the graph constructed by Qwen3-8B-GRPO allows this evidence to be retrieved under the same downstream retrieval pipeline.

In contrast, retrieval over the graph constructed by the Base model is dominated by several malformed nodes whose descriptions reproduce fragments of the extraction prompt.
For example, the entity \emph{Kashmir} has a description beginning with ``the location where the event occurred. 
The entire output must be written in English\ldots''. 
These noisy nodes occupy high-ranking retrieval positions, while the evidence-bearing \emph{New Jersey Drive} entity is not retrieved.

\subsection{Analysis}
\label{app:case-analysis}

This case study highlights a downstream consequence of graph extraction quality that is not captured by graph size alone.
The benefit of GRPO training is not simply that it produces fewer entities and relationships, but that the resulting graph contains a cleaner set of candidates for subsequent retrieval.
Under LightRAG's retrieval pipeline, every extracted node may compete for a limited number of high-ranking positions. Consequently, peripheral or malformed nodes can reduce the visibility of otherwise relevant evidence even when that evidence is present in the graph.

The comparison in \texttt{qa\_466} illustrates this effect. 
The graph produced by  Qwen3-8B-GRPO provides a retrieval space in which the answer-relevant entity can surface, whereas retrieval over the base-model graph is affected by noisy candidates. 
Thus, preserving answer-relevant information during extraction is necessary but not sufficient: the organization and quality of the surrounding graph also determine whether that information remains accessible to the downstream retriever.

This observation provides a qualitative explanation for the quantitative trends reported in \S\ref{sec:main-results}. 
GRPO training encourages a more selective graph representation, reducing unnecessary retrieval competition while retaining information useful for question answering. 
For this example, the resulting change in retrieval behavior is sufficient to alter the final outcome: Qwen3-8B-GRPO answers the question correctly, while the base model returns ``insufficient information''. 
Rather than treating graph compactness as an objective by itself, this case suggests that its value lies in producing a higher-quality retrieval space for downstream reasoning and answer generation.

\end{document}